%% file: main.tex
\documentclass[10pt,twocolumn,letterpaper]{article}

\usepackage[pagenumbers]{cvpr}     
\usepackage{colortbl} 
\usepackage[table]{xcolor}
\input{preamble}

\definecolor{cvprblue}{rgb}{0.21,0.49,0.74}

\definecolor{gr}{HTML}{E3EDD9}
\definecolor{bg}{HTML}{F0F0F0}

\usepackage[pagebackref,breaklinks,colorlinks,allcolors=cvprblue]{hyperref}

\def\confName{CVPR}
\def\confYear{2027}

\title{Pair-IQA: Reference-based Image Quality Assessment via Guided Inspection}

\author{%
Guanyi Qin$^{1,2}$, Bohan Fu$^{3}$, Wenjie Liao$^{2,4}$,
Fazhan Zhang$^{3}$, Runze Hu$^{3}$, Lei Zhang$^{2,5,\dagger}$\\[2pt]
$^{1}$\,National University of Singapore\enspace
$^{2}$\,OPPO Research Institute\enspace
$^{3}$\,Beijing Institute of Technology\\
$^{4}$\,Nankai University\enspace
$^{5}$\,The Hong Kong Polytechnic University\\
{\ttfamily\small guanyi.qin@u.nus.edu}\\
{\small $^{\dagger}$\,Corresponding author (cslzhang@comp.polyu.edu.hk)}%
}

\begin{document}
\maketitle
\input{Sections/0_Abstract}
\input{Sections/1_Introduction}
\input{Sections/2_RelatedWork}
\input{Sections/3_Methodology}
\input{Sections/4_Experiments}
\input{Sections/5_Conclusion}

{
    \small
    \pdfbookmark[1]{\refname}{references}
    \bibliographystyle{ieeenat_fullname}
    \bibliography{main}
}

\onecolumn
\appendix
\input{appendix}

\end{document}

%% file: preamble.tex
\usepackage{booktabs}
\usepackage{amssymb}
\usepackage{amsmath}
\usepackage{multirow}
\usepackage{pifont}
\newcommand{\red}[1]{{\color{red}#1}}

\usepackage{colortbl}
\definecolor{priqarow}{HTML}{E8F4FD}
\definecolor{gainsrow}{HTML}{F2F2F2}
\usepackage{nicematrix}
\usepackage{tabularx}
\usepackage{listings}
\usepackage[breakable]{tcolorbox}
\tcbset{promptbox/.style={
    breakable,
    colback=black!2,
    colframe=black!35,
    boxrule=0.4pt,
    arc=1mm,
    left=4pt,right=4pt,top=4pt,bottom=4pt,
    fonttitle=\bfseries\small
}}
\lstdefinestyle{promptstyle}{
    basicstyle=\ttfamily\scriptsize,
    breaklines=true,
    columns=fullflexible,
    keepspaces=true,
    showstringspaces=false
}

%% file: Sections/0_Abstract.tex
\begin{abstract}
Owing to their strong semantic understanding and reasoning capabilities, vision-language models (VLMs) have been successfully employed for blind or no-reference image quality assessment (IQA). While these capabilities offer a basis for comparing an image with a content-aligned reference of it, existing VLM-based IQA methods often  focus on their shared content while overlooking their differences in textures, edges, and artifacts that determine perceptual preference. To address this challenge, we propose \textbf{Pair-IQA}, a reference-based IQA framework integrating pairwise preference learning with question-guided visual inspection. First, Pair-IQA jointly evaluates an image and its content-aligned reference and learns how their visual differences affect relative perceptual quality. We optimize this comparison process through reward-based training, without distilled trajectories or human-annotated tool-use traces. Second, Pair-IQA introduces two complementary tools: a \textit{Synchronized Zoom Viewer} for examining corresponding local regions and a \textit{Tone Equalizer} for exposing quality cues obscured by intensity mismatches. A \textit{Tool Question} connects each inspection to a specific uncertainty, guiding tool selection and the interpretation of returned evidence. Pair-IQA consequently proceeds from provisional judgment to targeted inspection and final assessment, allowing visual evidence to support or revise the initial preference. Experiments demonstrate the effectiveness and data efficiency of Pair-IQA on pairwise and full-reference IQA benchmarks. Code and models are available \href{https://github.com/narthchin/Pair-IQA}{here}.
\end{abstract}

%% file: Sections/1_Introduction.tex
\section{Introduction}

\begin{figure}[!t]
    \centering
    \includegraphics[width=0.92\columnwidth]{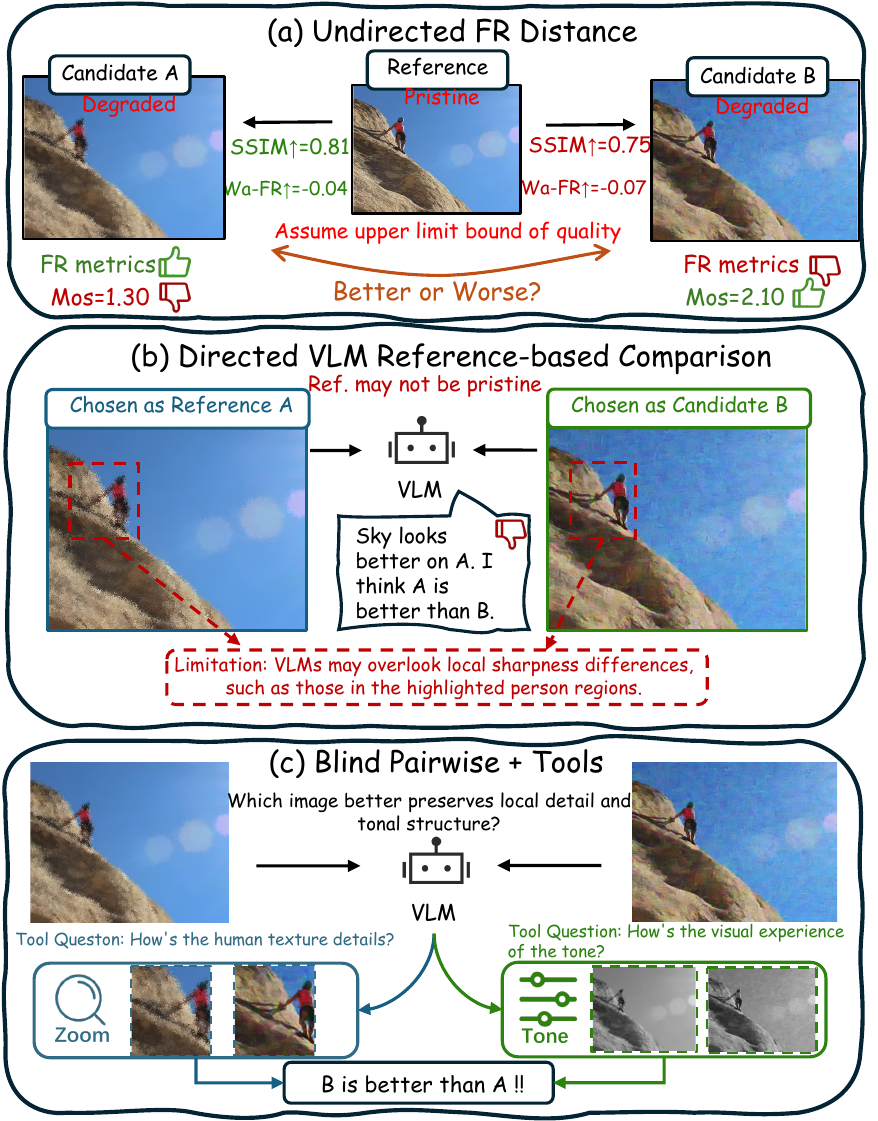}
    \vspace{-2mm}
    \caption{\textbf{Conceptual overview}. (a) Conventional FR-IQA ranks candidates based on their perceptual fidelity to a pristine reference, but the resulting order may disagree with human perceptual preference. (b) VLMs can directly compare a candidate image with a content-aligned reference of it without requiring exact pixel-wise correspondence, yet most existing VLM-based IQA methods focus on salient image content and overlook decisive quality cues. (c) Pair-IQA connects quality comparison with a Tool Question targeted at visual inspection, without assuming that the reference is pristine or perceptually superior.}
    \label{fig:motivation}
    \vspace{-3mm}
\end{figure}

Image quality assessment (IQA) is crucial to the development and evaluation of image processing systems~\cite{wang2009mean}. With rapid advances in vision-language models (VLMs)~\cite{li2023blip,liu2023visual,bai2025qwen3}, a growing body of research has explored quality score prediction~\cite{wang2023exploring,zhang2023blind,you2025teaching}, distortion analysis~\cite{wu2024q,you2024depicting,chen2024qground}, and language-based quality reasoning~\cite{wu2024towards,li2026q,cai2025qponder,liang2026zoomiqa}. Subsequent efforts have improved the consistency of VLM predictions with human perceptual judgments~\cite{wu2023q,zhou2024vision}. Nevertheless, most existing methods remain centered on blind or no-reference (NR) IQA, assessing images individually.

In many practical scenarios, the task of IQA is instead to judge the quality of an image based on a content-aligned reference of it. Conventional full-reference (FR) IQA assesses a candidate image by measuring its perceptual fidelity against a pristine reference~\cite{wang2004image,zhang2018unreasonable,ding2020image}. In this formulation, the reference serves as the fidelity anchor, while greater fidelity is used as a proxy for better perceptual quality. However, such a pristine reference may not be always available~\cite{zheng2021learning}, and reference-relative pixel or feature differences may disagree with human perceptual preferences \cite{gu2020pipal,chen2025toward,blau2018perception}, as illustrated in Fig.~\ref{fig:motivation}(a). VLMs offer an alternative way to reference-based IQA without assuming that the reference is pristine or perceptually superior. Here, the reference provides corresponding content for comparison rather than a fixed quality upper bound. Content alignment retains approximate spatial correspondence \textbf{\textit{without requiring pixel-wise registration}}. VLMs' visual-semantic priors provide a strong basis for relating visible defects to image content and reasoning about how they affect the viewing experience~\cite{liu2023visual,wu2024q}. However, most existing VLM-based IQA methods \cite{wu2023q,you2024depicting,zhou2024vision,wu2024qbench,zhang2024qbenchplus} focus on understanding image contents and their global appearance, such as structures and brightness, without sufficient examination on their subtle differences in textures, edges, and artifacts, as illustrated in Fig.~\ref{fig:motivation}(b). Guiding further inspection requires identifying what remains uncertain and what evidence could resolve it~\cite{yao2023react,wu2024vstar,shao2024visualcot}. Without such guidance, taking both as input does not guarantee that the decisive  evidence is examined.

Building on pairwise learning in IQA~\cite{liu2017rankiqa,wu2025visualquality,prashnani2018pieapp} and comparative VLM training~\cite{zhu2024adaptive}, we seek to learn perceptual preferences by examining quality differences between a candidate and its content-aligned reference, without treating the reference as a perceptual quality upper bound. There are two main challenges. \textit{First, learning to weigh competing quality cues.} General visual priors and single-image scoring ability of VLMs do not directly establish how visual defects could influence preference~\cite{wu2024qbench,zhang2024qbenchplus}. Training must align comparative decisions with perceptual judgments while learning inspection behaviors without annotated reasoning trajectories. \textit{Second, acquiring and interpreting decisive visual evidence.} When the initial observation is insufficient, the model must identify what remains uncertain, determine where and how to inspect, and connect the acquired evidence to the comparison~\cite{su2025pixelreasoner,zheng2026deepeyes}. Each inspection should address a specific uncertainty and establish if the provisional preference should be supported or revised.

To address these challenges, we propose \textbf{Pair-IQA}, a reference-based IQA framework integrating \textbf{preference learning} with \textbf{question-guided visual inspection}, as illustrated in Fig.~\ref{fig:motivation}(c). Pair-IQA evaluates a candidate and its reference and directly predicts their perceptual outcomes, without assuming that the reference is pristine or perceptually superior. The process addresses two linked questions: \emph{which image has better perceptual quality} and, when the initial observation is insufficient, \emph{what additional visual evidence is needed to verify the comparison}. We formulate comparison as a sequential decision process comprising provisional judgment, optional targeted inspection, and final assessment. Through Group Relative Policy Optimization (GRPO)~\cite{shao2024deepseekmath,guo2025deepseek}, task-level rewards train preference prediction and tool-use behavior without distilled trajectories or human-annotated tool-use traces. This learning formulation makes the desired comparison outcome explicit, while allowing the model to acquire additional evidence when its initial observation is insufficient.

To acquire this evidence, Pair-IQA introduces two complementary tools. A \textit{Synchronized Zoom Viewer} is employed to crop spatially corresponding patches from both images and provides enlarged views, making local differences in details, textures, edges, and artifacts easier to examine. A \textit{Tone Equalizer} is employed to reduce mismatches between the intensity distributions of the two images, exposing structural and textural cues that may otherwise be obscured. These operations adapt the inspection scale, spatial focus, or viewing condition while preserving access to the original images for the final judgment. They supplement the model's content understanding with observations of the specific visual characteristics relevant to the comparison. Further, to make this inspection purposeful, Pair-IQA generates a \textit{Tool Question} that states what remains uncertain and what evidence could resolve it. The question guides tool selection, specifies where or how to inspect, and interprets the returned observation. Pair-IQA then integrates the acquired evidence with its provisional judgment, allowing the initial preference to be confirmed or revised. This \emph{inspect-and-decide} process connects preference learning with targeted observation: the learning objective establishes what to judge, while question-guided inspection helps the model obtain the evidence needed to judge it.

Our main contributions are summarized as follows:

\begin{itemize}
    \item We propose Pair-IQA, a VLM-based framework for reference-based IQA that directly learns perceptual preferences between a candidate and its content-aligned reference, without assuming that the reference is pristine or perceptually superior.

    \item We introduce question-guided visual inspection with a \textit{Synchronized Zoom Viewer} and a \textit{Tone Equalizer}, making subtle quality cues accessible and connecting additional observations to specific comparison uncertainties.

    \item We optimize preference prediction and tool-use behavior through GRPO without distilled trajectories or human-annotated tool-use traces.
\end{itemize}Experiments evaluate Pair-IQA's agreement with perceptual preferences, while tool-use analyses examine how additional observations support or revise individual judgments. On KADID-10K~\cite{lin2019kadid}, Pair-IQA achieves an accuracy of 91.6\% with substantially fewer training samples, exceeding A-FINE's 88.3\%~\cite{chen2025toward} by 3.3 percentage points.

%% file: Sections/2_RelatedWork.tex
\section{Related Work}

\subsection{Image Quality Assessment (IQA)}

Traditional IQA methods can be generally divided into FR-IQA and NR-IQA methods. Classical FR metrics compare a target with a pristine reference through structural, information-theoretic, saliency-aware, or visibility-based similarity~\cite{wang2003multiscale,sheikh2006image,zhang2011fsim,zhang2014vsi,mantiuk2011hdr}, while learning-based methods model perceptual discrepancy using deep representations and hierarchical attention~\cite{prashnani2018pieapp,ding2020image,lao2022attentions,chen2024topiq}. NR-IQA instead predicts quality directly from a single image~\cite{qin2023data,fu2026dr,zhou2025gamma}. When the available reference is imperfect, however, fidelity alone may not reflect relative perceptual quality, motivating generalized FR-IQA and assessment for enhanced images. Restoration-oriented IQA considers the balance between deterministic and statistical fidelity~\cite{zhou2022quality}, while PCQI~\cite{wang2015patch}, CKDN~\cite{zheng2021learning}, and A-FINE~\cite{chen2025toward} accommodate cases in which the test image may outperform its reference. Preference learning and learning-to-rank also infer quality orderings or calibrate pairwise comparisons into continuous scores~\cite{liu2017rankiqa}, although most formulations rely on a predefined reference and ultimately regress image quality.

\subsection{Vision-Language Models (VLMs) for IQA}

VLMs or multimodal large language models (MLLMs) ~\cite{li2023blip,bai2025qwen3,liu2023visual,dai2023instructblip} have increasingly been adapted to IQA for quality scoring, distortion identification, and language-based explanation~\cite{li2026q,wu2025visualquality,cai2025qponder}, allowing predictions to be accompanied by their perceptual evidence. Early benchmarks examine low-level defect perception, while quality-oriented instruction data and richer linguistic supervision develop more task-specific assessment and description capabilities~\cite{wu2024qbench,wu2024q,you2024depicting}. Text-defined quality levels, explicit content--distortion modeling, and attribute-aware representations have further improved alignment with human judgments~\cite{wu2023q,zhou2024vision,kwon2024attiqa}.
Relative comparison has also been explored through Compare2Score~\cite{zhu2024adaptive}, which maps comparative judgments to continuous quality scores. Nevertheless, most VLM-based IQA methods remain centered on single-image scoring and description. In contrast, our Pair-IQA directly uses paired inputs for fine-grained comparative reasoning and evidence-based explanation.

%% file: Sections/3_Methodology.tex
\section{Methodology}

\begin{figure*}[!t]
    \centering
    \includegraphics[width=\textwidth]{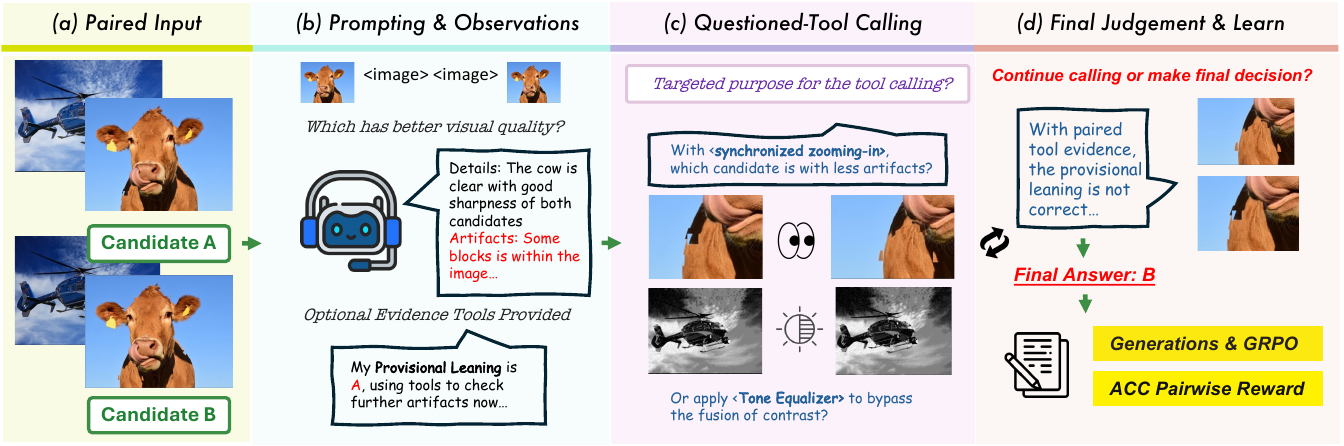}
    \vspace{-6mm}
    \caption{\textbf{Overview of Pair-IQA}. (a) Two content-aligned candidates are jointly provided without a privileged reference. (b) The VLM forms a provisional preference and decides whether the initial observation is sufficient. (c) A decision-relevant Tool Question routes synchronized zoom or tone equalization to acquire paired evidence. (d) The evidence updates the final judgment, while GRPO learns the inspect-and-decide policy from pairwise accuracy.}
    \label{fig:method_overview}
    \vspace{-3mm}
\end{figure*}

\subsection{Problem Formulation}

Let $I_A$ and $I_B$ denote two content-aligned images whose perceptual qualities are to be compared. Unlike conventional FR-IQA, in this work neither $I_A$ nor $I_B$ is designated as a pristine reference. Each image has an underlying perceptual quality, $q_A=q(I_A)$ and $q_B=q(I_B)$, represented either explicitly by a score or implicitly in human preference. The sign of $\Delta q=q_A-q_B$ defines the binary target:
\begin{equation}
    y =
    \left\{
    \begin{array}{ll}
        1, & \Delta q>0\;\;(I_A \succ I_B),\\
        0, & \Delta q<0\;\;(I_B \succ I_A),
    \end{array}
    \right.
\end{equation}
where $\succ$ means ``has better overall perceptual quality than.'' Given $(I_A,I_B)$, the objective is to learn a policy $\pi_\theta$ that predicts $\hat{y}\in\{0,1\}$. Unlike absolute quality prediction or estimating an unsigned reference-relative discrepancy, here the prediction target is the human preference between the candidates. This formulation captures quality orderings beyond fidelity to a privileged reference, including cases in which both candidates are imperfect or an enhanced candidate is perceptually superior to its counterpart.

\subsection{Framework Overview}

As illustrated in Figure~\ref{fig:method_overview}, Pair-IQA casts pairwise quality assessment as a bounded \emph{inspect-and-decide} process. Given the image pair $\mathcal{X}=(I_A,I_B)$, the VLM compares detail preservation, visible artifacts, tone and contrast, and color fidelity to form an initial rationale $r_0$ and a provisional preference $p_0$. It then determines whether the original view supports a reliable decision or whether additional visual evidence is needed, choosing between two actions:
\begin{center}
    \small
    $a_0 \in \{$\texttt{<answer>}, \texttt{<tool\_call>}$\}$.
\end{center}
Selecting \texttt{<answer>} terminates the interaction with $\hat{y}=p_0$. Otherwise, the model formulates a Tool Question $Q$, selects an evidence operator $T_k$, and specifies its parameters $\phi_k$, yielding the call $c=(Q,k,\phi_k)$. Note that at most one tool call is allowed to be issued per interaction step.

The requested operator is applied symmetrically to the two candidates and returns the evidence $E_c=(E_A^k,E_B^k)$, with each observation retaining the identity of its source image. The original pair and initial analysis remain available, so the evidence is interpreted comparatively rather than as two independent views. After answering $Q$ from the returned observation, the model revisits its provisional preference and produces the final rationale $r_1$ and decision $\hat{y}$. The complete interaction is summarized by:
\begin{equation}
    \begin{array}{rcl}
        (r_0,p_0,a_0) & = & \pi_\theta(\mathcal{X}),\\
        E_c & = & T_k(\mathcal{X};\phi_k)
                   =\left(E_A^k,E_B^k\right),\\
        (r_1,\hat{y}) & = & \pi_\theta(\mathcal{X},r_0,p_0,Q,E_c).
    \end{array}
\end{equation}
In the above equation, the second and third actions apply only after a tool call. An invalid call or malformed intermediate response is redirected to a final-answer request so that the interaction remains bounded.

Pair-IQA is optimized with GRPO~\cite{shao2024deepseekmath} using outcome-level supervision. A completed response is considered valid when it contains a non-empty rationale and exactly one binary answer, with no residual tags. Let $\mathbf{1}_{\mathrm{fmt}}$ denote this format condition. For a sampled trajectory $o$, the reward is:
\begin{equation}
    R(o,y)=
    \lambda_{\mathrm{acc}}\mathbf{1}[\hat{y}(o)=y]
    +\lambda_{\mathrm{fmt}}\mathbf{1}_{\mathrm{fmt}}(o).
\end{equation}
The first term in the above formula evaluates the final preference, and the second term enforces a valid response structure. Neither term prescribes the tool, inspection region, or Tool Question; these behaviors are learned from their effect on the final decision rather than from distilled reasoning trajectories or annotated tool-use traces.

\subsection{Toolset}

Our toolset contains two deterministic, training-free visual operators. Both act symmetrically on the image pair and return separate evidence images for Candidate A and Candidate B. They do not compute a preference by themselves; instead, they modify the scale, spatial focus, or viewing condition under which the VLM performs the comparison.

\vspace{+1mm}
\noindent\textbf{Synchronized Zoom Viewer.}
The Synchronized Zoom Viewer targets localized differences such as blur, texture loss, damaged edges, ringing, blocking, and pixel-level artifacts. The model specifies a bounding box $b=(x_1,y_1,x_2,y_2)$ in normalized coordinates. The same normalized box is mapped to the spatial dimensions of both candidates, ensuring that the returned crops depict corresponding content even when the input resolutions differ.

To make the tool robust to imprecise localization by the VLM, we refine a valid requested box within a local neighborhood. We first resize the pair to a common analysis resolution and construct a local-detail map:
\begin{equation}
    S = 0.45\widetilde{\|\nabla Y_A\|}
      + 0.45\widetilde{\|\nabla Y_B\|}
      + 0.10\widetilde{\|I_A-I_B\|_1},
\end{equation}
where $Y_A$ and $Y_B$ are luminance maps and $\widetilde{\cdot}$ denotes robust normalization. The first two terms favor regions containing informative edges and textures in either candidate, while the last term gives a small preference to locations exhibiting an observable pairwise difference. Among boxes near the model-proposed location, the viewer selects the one with the largest aggregated $S$ while preserving the requested center and scale as a spatial prior. It then extracts the raw A/B crops and enlarges them to a common viewing scale. Thus, the tool improves the visibility of local evidence without synthesizing or altering the underlying image content.

\vspace{+1mm}
\noindent\textbf{Tone Equalizer.}
The Tone Equalizer supports comparisons in which global brightness or saturation dominates the initial view and obscures structures, textures, or color artifacts. It maps both candidates toward a shared luminance space rather than mapping either candidate to the other. For each $I_i$, where $i\in\{A,B\}$, the luminance is
\begin{equation}
    Y_i=0.2126R_i+0.7152G_i+0.0722B_i,
\end{equation}
from which we obtain five quantiles $q_i^m$ at probabilities $m\in\{0.10,0.25,0.50,0.75,0.90\}$. Their pairwise midpoint is $\bar{q}^{m}=(q_A^m+q_B^m)/2$, and an image-specific gamma is selected by fixed discrete search:
\begin{equation}
    \gamma_i =
    \mathop{\mathrm{arg\,min}}_{\gamma\in[0.65,1.55]}
    \frac{1}{5}\sum_m
    \left((q_i^m)^\gamma-\bar{q}^{m}\right)^2.
\end{equation}
This produces a tone-adjusted luminance
$Y_i'=Y_i^{\gamma_i}$. To reduce saturation dominance while retaining muted evidence of color casts and color artifacts, we form
\begin{equation}
    E_i^{\mathrm{tone}}
    =Y_i'\mathbf{1}
    +\alpha\left(
       \frac{Y_i'}{Y_i}I_i-Y_i'\mathbf{1}
    \right),
    \qquad \alpha=0.35.
\end{equation}
The returned low-chroma views are supplementary evidence rather than independent quality predictions. They instantiate $E_c$ in the evidence-conditioned update $(r_1,\hat{y})=\pi_\theta(\mathcal{X},r_0,p_0,Q,E_c)$, allowing the VLM to verify whether structural or textural differences persist after photometric equalization before updating its provisional preference.

\subsection{Tool Question-Guided Inspection}

A tool becomes useful only when its output resolves a decision-relevant uncertainty. Pair-IQA therefore formulates a Tool Question before acquiring additional evidence. After the initial rubric-based comparison, the model identifies a perceptual aspect that is close, subtle, contested across dimensions, or supported only with moderate confidence. It retains its provisional leaning and expresses the missing evidence as a concrete comparative question $Q$, rather than invoking a tool without an inspection objective. When the tool-call action is selected, the response follows a compact structured format as follows:
\begin{center}
    \small
    \begin{tabular}{@{}l@{}}
        \quad\texttt{Provisional leaning: ...} \\
        \quad\texttt{Tool question: ...} \\
        \texttt{<tool\_call>...</tool\_call>}
    \end{tabular}
\end{center}The question also determines how the pair should be inspected. Questions about sharpness, texture, edge integrity, or localized artifacts are routed to the Synchronized Zoom Viewer and identify the regions to be examined, whereas questions about global brightness, contrast, saturation, clipping, or tone dominance are routed to the Tone Equalizer. In the call $c=(Q,k,\phi_k)$, $k$ selects the evidence operator and $\phi_k$ provides the required parameters, such as a normalized crop box. Passing $Q$ through the tool interface and returning it with the evidence builds the link between the model's uncertainty and the observation requested to resolve it.

After receiving the evidence $E_c$, the model first answers $Q$ using the corresponding A/B evidence and then updates the overall preference. This separates \emph{what the model needs to verify} from \emph{how the evidence affects the decision}: local evidence may confirm the provisional winner, reduce confidence in it, reverse the comparison, or be inconclusive. Because the tool trajectory is rewarded only through final-answer correctness and response validity, questions and calls that fail to provide useful discriminative evidence will receive no credit. In this way, we turn the quality reasoning output from a post-hoc description into a controller for purposeful inspection while keeping the judgment grounded in both the original images and the acquired evidence.

%% file: Sections/4_Experiments.tex
\section{Experiments}
\label{sec:experiments}

\subsection{Implementation Details}

We instantiate Pair-IQA with Qwen3-VL-8B-Instruct~\cite{bai2025qwen3} and perform full-parameter GRPO \cite{shao2024deepseekmath} training on KADID-10K. Following the content-independent split and pairwise protocol of A-FINE~\cite{chen2025toward}, the training set contains $49$ source contents and $6{,}125$ distorted candidates. Each candidate is placed first in turn and paired with up to seven randomly sampled same-content alternatives, producing $42{,}875$ ordered pairs whose binary targets follow the presented subjective-score order.

We train for $10$ epochs on $16$ NVIDIA A800 GPUs for approximately $36$ hours, using a learning rate of $2\times10^{-6}$, a per-device batch size of $8$, four completions per prompt, a KL coefficient of $0.04$, clipping coefficients of $3\times10^{-4}$ and $4\times10^{-4}$, and accuracy/format reward weights of $1.0/0.2$. Inputs, responses, and interactions are capped at $1{,}048{,}576$ pixels, $448$ tokens, and three turns. Both tools are parameter-free CPU operations. Zoom Viewer uses a $512$-pixel analysis view and returns crops with a maximum long edge of $640$ pixels, while Tone Equalizer searches $160$ gamma values in $[0.65,1.55]$. Evaluation uses deterministic decoding for reproducibility. Prompts used in experiments are listed in \textbf{Appendix~A}.

\subsection{Evaluation Setting}

\noindent\textbf{Datasets.} Following A-FINE~\cite{chen2025toward}, which is a generalized reference-based IQA model, we evaluate Pair-IQA on KADID-10K~\cite{lin2019kadid}, TID2013~\cite{ponomarenko2015image}, and PIPAL~\cite{gu2020pipal}, using $13{,}855$, $4{,}235$, and $32{,}760$ same-content test pairs from $16$, $5$, and $40$ source contents, respectively. Pairwise targets are determined from subjective quality scores in the presented A/B order. Pair-IQA receives two candidate images as input without assuming one of them has privileged quality. 

We further evaluate $30{,}514$ strict-preference pairs from DiffIQA \cite{chen2025toward} and follow A-FINE in reporting two role-defined directions: Ref.$>$Test when the reference image is perceptually preferred and Ref.$<$Test otherwise. These directions are independent of the presented A/B order.

\vspace{+1mm}
\noindent\textbf{Primary Metric.} We report pairwise preference accuracy:
\begin{equation}
    \mathrm{Acc}(\mathcal{D}) =
    \frac{1}{N}\sum_{n=1}^{N}
    \mathbf{1}[\hat{y}_n=y_n].
\end{equation}
For DiffIQA, we report direction-specific accuracies and their weighted aggregate, using weights $0.63$ and $0.37$ for Ref.$<$Test and Ref.$>$Test, respectively. Unless noted, accuracies are reported on a $0$--$100$ scale.

\vspace{+1mm}
\noindent\textbf{Compared Methods.} For a comprehensive evaluation, we compare the following three types of methods. 

\noindent\textbf{\ding{182}\,Conventional FR-IQA.} On synthetic benchmarks, each baseline is additionally given the dataset-supplied pristine source as a shared reference $I_R$, providing an informational advantage over Pair-IQA. Candidate rankings are then obtained from scores for $(I_R,I_A)$ and $(I_R,I_B)$.

\noindent\textbf{\ding{183}\,VLM-based baselines.} We compare with VisualQuality-R1~\cite{wu2025visualquality}, a quality-oriented model trained with ranking rewards, and the tool-augmented Tool-IQA~\cite{qin2026tooliqaaugmentingimagequality}. Both the two methods independently score $I_A$ and $I_B$ in two forward passes and rank the resulting scores. VisualQuality-R1 is reproduced on Qwen3 and trained on KADID-10K.

\noindent\textbf{\ding{184}\,Paired comparison.} Qwen3-VL-8B \cite{bai2025qwen3} directly compares $(I_A,I_B)$ without task-specific training. Qwen3-VL-8B-FT (Qwen3 finetuned) uses the same paired input with ACC-only reward training. These two models and our Tool-IQA receive no pristine source $I_R$ and produce a joint preference rather than separate per-image scores.

\subsection{Main Results}

\begin{table*}[t]
    \centering
    \small
    \caption{Pairwise accuracy on conventional IQA and DiffIQA benchmarks. Conventional Avg. is weighted by test-pair count; DiffIQA Avg. uses $63{:}37$ direction weights. All Avg. averages the Conventional and DiffIQA aggregates. Gains are percentage-point differences between Pair-IQA and its best competing method in each column. Averages and gains are computed before rounding.}
    \label{tab:overall}
    \vspace{-2mm}
    \setlength{\tabcolsep}{3.4pt}
    \renewcommand{\arraystretch}{0.98}
\begin{NiceTabular*}{\textwidth}{@{\extracolsep{\fill}}clcccccccc@{}}
        \toprule
        & & \multicolumn{4}{c}{\textbf{Conventional IQA}} & \multicolumn{3}{c}{\textbf{DiffIQA}} & \\
        \cmidrule(lr){3-9}
        & \textbf{Method} & \textbf{TID2013} & \textbf{KADID} & \textbf{PIPAL} & \textbf{Avg.} &
        \textbf{Ref.$<$Test} & \textbf{Ref.$>$Test} & \textbf{Avg.} & \textbf{All Avg.} \\
        \midrule
        \multirow{8}{*}{\textit{Conventional}}
        & PSNR & 75.8 & 74.8 & 70.7 & 72.2 & 18.2 & 92.1 & 45.5 & 58.9 \\
        & SSIM~\cite{wang2004image} & 68.9 & 74.0 & 72.1 & 72.4 & 20.1 & 93.0 & 47.1 & 59.7 \\
        & MS-SSIM~\cite{wang2003multiscale} & 83.4 & 81.8 & 72.5 & 75.9 & 20.1 & 93.0 & 47.1 & 61.5 \\
        & FSIM~\cite{zhang2011fsim} & 86.0 & 83.4 & 76.2 & 79.0 & 20.2 & \textbf{93.1} & 47.2 & 63.1 \\
        & VSI~\cite{zhang2014vsi} & 87.3 & 84.8 & 76.2 & 79.5 & 19.7 & \textbf{93.1} & 46.9 & 63.2 \\
        & LPIPS-FT~\cite{zhang2018unreasonable} & 72.5 & 78.2 & 71.7 & 73.5 & 35.4 & 91.6 & 56.2 & 64.9 \\
        & DISTS-FT~\cite{ding2020image} & 78.4 & 81.9 & 72.1 & 75.3 & 38.2 & 89.5 & 57.2 & 66.2 \\
        & AHIQ-FT~\cite{lao2022attentions} & 81.0 & 79.7 & 74.9 & 76.7 & 78.4 & 73.8 & 76.7 & 76.7 \\
        \midrule
        \multirow{5}{*}{\textit{Generalized}}
        & VIF~\cite{sheikh2006image} & 78.5 & 75.2 & 72.4 & 73.7 & 20.0 & 92.8 & 46.9 & 60.3 \\
        & PCQI~\cite{wang2015patch} & 66.6 & 65.4 & 56.7 & 59.9 & 17.3 & 90.3 & 44.3 & 52.1 \\
        & SFSN~\cite{zhou2021sfsn} & 75.6 & 70.5 & 69.8 & 70.5 & 19.5 & 89.6 & 45.4 & 58.0 \\
        & CKDN~\cite{zheng2021learning} & 76.9 & 70.9 & 79.8 & 77.1 & 33.3 & 82.4 & 51.5 & 64.3 \\
        & A-FINE~\cite{chen2025toward} & 88.1 & 88.3 & 81.0 & 83.6 & 78.5 & 82.3 & 79.9 & 81.7 \\
        \midrule
        \multirow{4}{*}{\textit{VLM-based}}
        & Qwen3-VL-8B~\cite{bai2025qwen3} & 80.2 & 79.9 & 73.1 & 75.5 & 71.4 & 76.5 & 73.3 & 74.4 \\
        & Qwen3-VL-8B-FT & 85.6 & 84.7 & 75.0 & 78.5 & 73.2 & 78.0 & 75.0 & 76.8 \\
        & VisualQuality-R1~\cite{wu2025visualquality} & 84.1 & 83.2 & 75.3 & 78.2 & 72.3 & 77.1 & 74.1 & 76.1 \\
        & Tool-IQA~\cite{qin2026tooliqaaugmentingimagequality} & 84.5 & 83.9 & 76.0 & 78.9 & 72.7 & 78.2 & 74.7 & 76.8 \\
        \cmidrule(lr){2-10}
\rowcolor{priqarow}
&
  \textbf{\textit{Pair-IQA (Ours)}}
  & \textbf{92.0} & \textbf{91.6} & \textbf{83.1}
  & \textbf{86.2} & \textbf{82.6} & 85.3
  & \textbf{83.6} & \textbf{84.9} \\

\rowcolor{gainsrow}
&
  \textit{Gains}
 & \red{$+3.9$} & \red{$+3.3$} & \red{$+2.1$}
  & \red{$+2.6$} & \red{$+4.1$} & \red{$-7.8$}
  & \red{$+3.7$} & \red{$+3.1$} \\

\bottomrule
\end{NiceTabular*}
\end{table*}

Table~\ref{tab:overall} presents the experimental results on the benchmarks. We can have the following findings.

\vspace{+1mm}
\noindent\textbf{Conventional and Generalized Methods.} Many compared methods perform within a relatively narrow range on conventional benchmarks, where the distance to a pristine source has already provided an informative ranking cue. However, this apparent similarity does not imply a directional understanding. On DiffIQA, most fidelity-driven methods exceed $89\%$ for Ref.$>$Test but fall below $39\%$ in the reverse direction because greater fidelity no longer indicates better quality. Generalized approaches such as A-FINE can alleviate this unbalanced directional bias, providing a better balance at $78.5/82.3$.

\vspace{+1mm}
\noindent\textbf{VLM-based Methods.} Direct Qwen3-VL comparison and the independent scoring of VisualQuality-R1 and Tool-IQA produce substantially more balanced results across the two DiffIQA directions than conventional fidelity-based IQA methods. Their DiffIQA averages range from $73.3$ to $74.7$, indicating that both strategies reduce the reference bias but remain limited on subtle paired differences. ACC-only paired fine-tuning further improves Qwen3-VL, while Pair-IQA achieves the strongest overall performance with learned comparative inspection.

\vspace{+1mm}
\noindent\textbf{Pairwise Comparison.} Pair-IQA reaches $82.6/85.3$ for Ref.$<$Test and Ref.$>$Test because it assigns neither candidate a privileged role and infers the preference from joint comparative evidence. Its weighted DiffIQA average is $83.6$, exceeding A-FINE by $3.7$ points. Its leading overall average of $84.9$ therefore reflects consistent quality ordering rather than reliance on either a pristine-reference prior or independently calibrated scores.

\subsection{Qualitative Analysis}

\begin{figure*}[t]
    \centering
    \includegraphics[width=\textwidth]{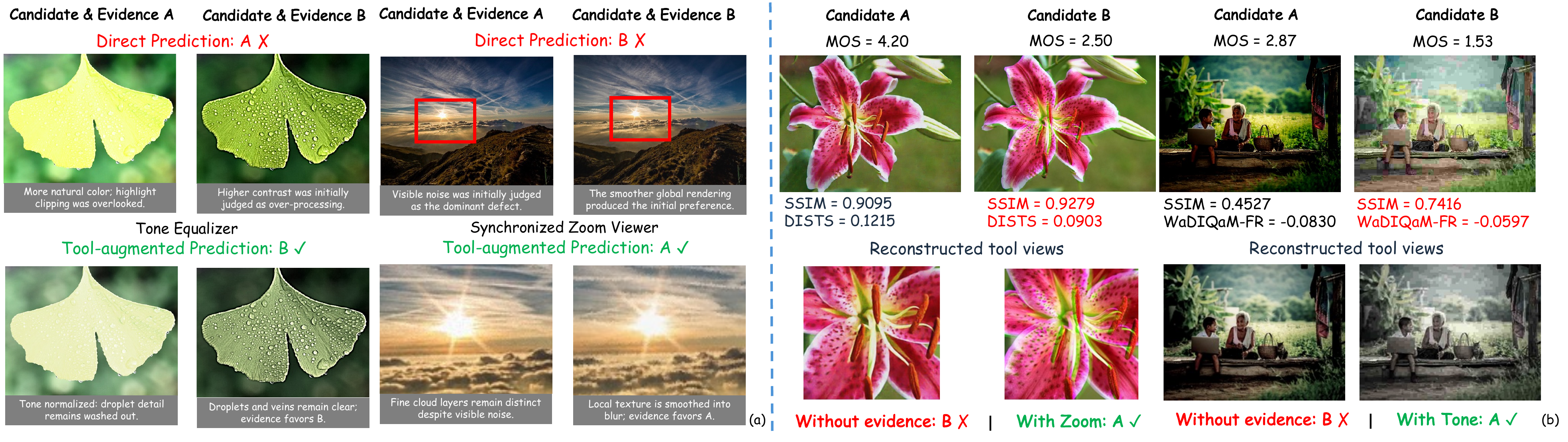}
    \vspace{-6mm}
    \caption{Qualitative examples in which (a) tool evidence corrects the direct pairwise prediction, and (b) issues regarding conventional FR-IQA methods on certain distortions, compared with Pair-IQA performance.}
    \label{fig:qualitative_tool_flip}
    \vspace{-3mm}
\end{figure*}

\noindent\textbf{Tool-Evidence Guidance}. Fig.~\ref{fig:qualitative_tool_flip}(a) shows how acquired evidence changes an initially incorrect preference. In the leaf example, direct inference favors A because its color appears more natural; after the brightness and chroma dominance are reduced, candidate A remains washed out while candidate B retains droplets and leaf veins, thereby reversing the decision from A to B. In the cloud example, direct inference favors the smoother B, whereas synchronized magnification shows that A preserves fine cloud layers despite visible noise, while B smooths local texture into blurry artifacts, reversing the decision from B to A. The tools do not vote independently; each provides a controlled view that resolves a stated uncertainty while remaining grounded in the original pair. More qualitative examples with targeted questions are presented in \textbf{Appendix~B}.

\vspace{+1mm}
\noindent\textbf{FR-IQA Comparisons.}
Fig.~\ref{fig:qualitative_tool_flip}(b) illustrates disagreements between reference-based metric rankings and MOS-derived preferences. In the flower example, SSIM~\cite{wang2004image} and DISTS~\cite{ding2020image} favor B despite its lower MOS. Without tool evidence, Pair-IQA also favors B; synchronized magnification reveals conspicuous color fringing around its stamens, shifting the preference to A. In the second example, SSIM and WaDIQaM-FR~\cite{bosse2018deep} favor the brighter but heavily compressed B over the darker A. Pair-IQA initially also favors B, but tone equalization exposes its compression artifacts and loss of local structure, reversing the preference to A. These examples show how targeted inspection can reveal perceptually important defects and correct preference judgments when the tested FR metrics misrank the candidates.

\subsection{Tool-Behavior Analysis}

\noindent\textbf{Tool Effectiveness Before and After Training.} Table~\ref{tab:tool_usage} compares independent direct-only and tool-enabled pipelines on pairs. Plain/FT uses a direct-only prompt; FT denotes the ACC-trained Qwen3-VL-8B-FT model. Tool/Full includes Tool Questions and optional inspection, with Full denoting Pair-IQA. Routes are defined by the tool-enabled pipeline, while direct-only predictions are computed independently on the same subsets; their accuracies need not match even on the Answer route. The trained full pipeline shows larger relative gains on the Zoom and Tone routes ($11.7\%$ and $8.6\%$) than on the Answer route ($8.0\%$).

\begin{table}[t]
    \centering
    \scriptsize
    \caption{Route-conditioned accuracy of direct-only and tool-enabled pipelines on KADID-10K; routes are defined by the latter.}
    \label{tab:tool_usage}
    \vspace{-2mm}
    \renewcommand{\arraystretch}{1.02}
    \begin{minipage}[t]{0.49\columnwidth}
        \centering
        \setlength{\tabcolsep}{1.4pt}
        \begin{tabular*}{\linewidth}{@{\extracolsep{\fill}}l|rrr@{}}
            \toprule
            \multicolumn{4}{c}{\textbf{\textit{(a) Before Training}}} \\
            \midrule
            \textbf{Route} & \textbf{Rate} & \textbf{Plain/Tool} & $\mathbf{\Delta}$ \\
            \midrule
            Answer & 88.9 & $82.0/83.2$ & $+1.2$ \\
            Zoom & 5.3 & $60.5/64.4$ & $+3.9$ \\
            Tone & 5.8 & $65.5/63.9$ & $-1.6$ \\
            \midrule
            \textbf{All} & \textbf{100.0} & $\mathbf{79.9/81.1}$ & $\mathbf{+1.2}$ \\
            \bottomrule
        \end{tabular*}
    \end{minipage}
    \hfill
    \begin{minipage}[t]{0.49\columnwidth}
        \centering
        \setlength{\tabcolsep}{1.2pt}
        \begin{tabular*}{\linewidth}{@{\extracolsep{\fill}}l|rrr@{}}
            \toprule
            \multicolumn{4}{c}{\textbf{\textit{(b) After Training}}} \\
            \midrule
            \textbf{Route} & \textbf{Rate} & \textbf{FT/Full} & $\mathbf{\Delta}$ \\
            \midrule
            Answer & 88.1 & $88.5/95.6$ & $+7.1$ \\
            Zoom & 7.4 & $53.1/59.3$ & $+6.2$ \\
            Tone & 4.5 & $61.7/67.0$ & $+5.3$ \\
            \midrule
            \textbf{All} & \textbf{100.0} & $\mathbf{84.7/91.6}$ & $\mathbf{+6.9}$ \\
            \bottomrule
        \end{tabular*}
    \end{minipage}
    \vspace{-3mm}
\end{table}

\vspace{+1mm}
\noindent\textbf{Score-Gap Analysis Before and After Training.} We use the absolute KADID score gap, $\Delta_{\mathrm{MOS}}=|s_A-s_B|$, as a post-hoc proxy for pair difficulty; MOS is never exposed to the policy. Table~\ref{tab:score_gap} analyzes the $13{,}855$ distorted--distorted pairs for which both candidates have an official 1--5 MOS. The any-tool rate decreases monotonically with the score gap, from $18.03$ to $2.98$ before training and from $19.10$ to $3.62$ after training. Although pairs with $\Delta_{\mathrm{MOS}}<1.0$ constitute $45.7\%$ of the set, they account for $67.2\%$ of the after-training tool calls. Additional inspection therefore remains concentrated on perceptual near-ties, while clearly separated pairs are usually answered directly.

\begin{table}[t]
    \centering
    \scriptsize
    \caption{Tool use across KADID score gaps.}
    \label{tab:score_gap}
    \vspace{-2mm}
    \setlength{\tabcolsep}{1.8pt}
    \renewcommand{\arraystretch}{1.02}
    \begin{tabular*}{\columnwidth}{@{\extracolsep{\fill}}lrrrrrrr@{}}
        \toprule
        & & \multicolumn{3}{c}{\textbf{Before Training}} & \multicolumn{3}{c}{\textbf{After Training}} \\
        \cmidrule(lr){3-5}
        \cmidrule(lr){6-8}
        \textbf{$\Delta_{\mathrm{MOS}}$} & \textbf{Pairs} & \textbf{Tone} & \textbf{Zoom} & \textbf{Any} & \textbf{Tone} & \textbf{Zoom} & \textbf{Any} \\
        \midrule
        $[0,0.5)$ & 3,484 & 8.47 & 9.56 & 18.03 & 7.52 & 11.58 & 19.10 \\
        $[0.5,1.0)$ & 2,852 & 7.19 & 6.91 & 14.10 & 5.72 & 9.85 & 15.57 \\
        $[1.0,2.0)$ & 4,398 & 5.62 & 4.18 & 9.80 & 3.58 & 6.15 & 9.73 \\
        $\geq2.0$ & 3,121 & 2.08 & 0.90 & 2.98 & 1.48 & 2.14 & 3.62 \\
        \midrule
        \textbf{All} & \textbf{13,855} & \textbf{5.86} & \textbf{5.36} & \textbf{11.22} & \textbf{4.54} & \textbf{7.37} & \textbf{11.91} \\
        \bottomrule
    \end{tabular*}
    \vspace{-3mm}
\end{table}

\vspace{+1mm}
\noindent\textbf{Tool Activation Analysis.} Table~\ref{tab:joint_analysis}(a) characterizes tool selection before training and shows little dependence on absolute brightness. Tone usage instead rises from $4.6$ to $8.2$ across luminance-gap quintiles and from $3.6$ to $10.6$ across saturation-gap quintiles, while Zoom follows the opposite trend. The weak variation across pair-brightness groups suggests that tool selection is not dominated by exposure level alone. The sharper response to inter-image gaps indicates that Tone is invoked when global photometric differences may obscure structural evidence. Conversely, Zoom is favored when these gaps are small, consistent with uncertainty shifting toward localized texture, edge, or artifact cues. This complementary routing directs Tone toward \emph{relative photometric mismatch} and Zoom toward local evidence when global appearance is less discriminative. Explicit activation cases are presented in \textbf{Appendix~C}.

\vspace{+1mm}
\noindent\textbf{Independent Assessment of Tool Questions.} We audit 300 trajectories, evenly split between Zoom and Tone, using an independent multimodal GPT-5.6-SOL judge that observes the original pair, tool evidence, the Tool Question, and call arguments, but not the preference label or model prediction. As shown in Table~\ref{tab:joint_analysis}(c), $97.7\%$ of questions align with the selected tool's purpose, while support decreases to $87.3\%$ for call appropriateness and $82.0\%$ for evidence usefulness. This gap localizes most failures to tool execution rather than question formation. Zoom achieves perfect question alignment, whereas Tone provides stronger call and evidence support. Nevertheless, both tools receive an overall score above $4.0$. Detailed prompts are listed in \textbf{Appendix~D}.

\subsection{Ablation Study}

\noindent\textbf{Component Effectiveness.} Table~\ref{tab:joint_analysis}(b) compares five staged configurations on TID2013, KADID-10K, and PIPAL. ACC-only reward training improves the direct Qwen3-VL-8B inference by $5.4$, $4.8$, and $1.9$ points, respectively; this stage leads to the Qwen3-VL-8B FT baseline. The subsequent rows cumulatively add Zoom, Tone, and question-guided inspection. Adding Zoom yields further gains of $2.8$, $4.3$, and $4.5$ points, while Tone is nearly neutral on TID2013 and provides gains of $0.4$ and $0.3$ points on KADID-10K and PIPAL. The complete Pair-IQA reaches $92.0$, $91.6$, and $83.1$, improving over the preceding configuration by $3.7$, $2.2$, and $3.3$ points, respectively.

\begin{table}[t]
    \centering
    \scriptsize
    \caption{Ablation and tool-behavior analyses.}
    \label{tab:joint_analysis}
    \vspace{-2mm}
    \begin{minipage}[t]{0.52\columnwidth}
        \vspace{0pt}
        \centering
        \setlength{\tabcolsep}{0.7pt}
        \renewcommand{\arraystretch}{0.96}
        \begin{tabular*}{\linewidth}{@{\extracolsep{\fill}}llrr@{}}
            \toprule
            \multicolumn{4}{c}{\textbf{\textit{(a) Activation Rate}}} \\
            \midrule
            \textbf{Attribute} & \textbf{Group} & \textbf{Tone} & \textbf{Zoom} \\
            \midrule
            Pair bright. & Low/High & 7.1/5.8 & 4.3/5.0 \\
            Lum. gap & Low/High & 4.6/8.2 & 7.8/3.4 \\
            Sat. gap & Low/High & 3.6/10.6 & 8.5/2.0 \\
            \bottomrule
        \end{tabular*}
        \vspace{2pt}

        \setlength{\tabcolsep}{0.6pt}
        \renewcommand{\arraystretch}{0.98}
        \begin{tabular*}{\linewidth}{@{\extracolsep{\fill}}lrrr@{}}
            \toprule
            \multicolumn{4}{c}{\textbf{\textit{(b) Ablation Study}}} \\
            \midrule
            \textbf{Method} & \textbf{TID} & \textbf{KAD.} & \textbf{PIPAL} \\
            \midrule
            Qwen3-VL (Direct) & 80.2 & 79.9 & 73.1 \\
            \quad + Reward & 85.6 & 84.7 & 75.0 \\
            \quad + Zoom & 88.4 & 89.0 & 79.5 \\
            \quad + Tone & 88.3 & 89.4 & 79.8 \\
            \textbf{Pair-IQA (Ours)} & \textbf{92.0} & \textbf{91.6} & \textbf{83.1} \\
            \bottomrule
        \end{tabular*}
    \end{minipage}
    \hfill
    \begin{minipage}[t]{0.45\columnwidth}
        \vspace{0pt}
        \centering
        \setlength{\tabcolsep}{0.7pt}
        \renewcommand{\arraystretch}{1.02}
        \begin{tabular*}{\linewidth}{@{\extracolsep{\fill}}lrrr@{}}
            \toprule
            \multicolumn{4}{c}{\textbf{\textit{(c) Tool Question Audit}}} \\
            \midrule
            \textbf{Metric} & \textbf{Zoom} & \textbf{Tone} & \textbf{All} \\
            \midrule
            \multicolumn{4}{l}{\textit{Question Alignment}} \\
            Supported & 100.0 & 95.3 & \textbf{97.7} \\
            Uncertain & 0.0 & 4.0 & \textbf{2.0} \\
            Unsupported & 0.0 & 0.7 & \textbf{0.3} \\
            \midrule
            \multicolumn{4}{l}{\textit{Call Appropriateness}} \\
            Supported & 82.7 & 92.0 & \textbf{87.3} \\
            Uncertain & 6.0 & 4.0 & \textbf{5.0} \\
            Unsupported & 11.3 & 4.0 & \textbf{7.7} \\
            \midrule
            Evidence supp. & 78.7 & 85.3 & \textbf{82.0} \\
            Question score & 4.79 & 4.15 & \textbf{4.47} \\
            Overall score & 4.31 & 4.01 & \textbf{4.16} \\
            \bottomrule
        \end{tabular*}
    \end{minipage}
    \vspace{-1mm}
\end{table}

\vspace{+1mm}
\noindent\textbf{Cost and Efficiency.}
Table~\ref{tab:pair-efficiency} reports average input/output tokens summed over all requests per pair (ITokens/OTokens), with GPU hour (h) computed as inference duration multiplied by four allocated GPUs. Compared with two-pass Tool-IQA, Pair-IQA uses $73.3\%$/$71.9\%$ fewer input/output tokens, achieves $3.53\times$ the throughput, and reduces P95 latency and GPU hours by $56.9\%$ and $71.7\%$, respectively. Direct Qwen3 retains higher throughput and lower cost, while Pair-IQA achieves higher preference accuracy (see Table~\ref{tab:overall}). Further comparisons of fixed and adaptive tool-calling strategies, including different cropping and tone-alignment configurations, are provided in \textbf{Appendix E}.

\begin{table}[t]
\centering
\small
\setlength{\tabcolsep}{3pt}
\caption{Inference efficiency experiments.}
\label{tab:pair-efficiency}
\vspace{-2mm}
\resizebox{\columnwidth}{!}{%
\begin{tabular}{lrrrrr}
\toprule
Method
& ITokens
& OTokens
& Pairs/s $\uparrow$
& P95 (s) $\downarrow$
& GPU h $\downarrow$ \\
\midrule
Qwen3, direct
& 496.0 & 159.9 & 8.33 & 3.13 & 1.85 \\
Tool-IQA, 2-passes
& 4682.7 & 719.3 & 1.38 & 14.96 & 11.15 \\
\midrule
Pair-IQA, Ours
& 1251.3 & 201.8 & 4.87 & 6.45 & 3.16 \\
\bottomrule
\end{tabular}%
}
\vspace{-3mm}
\end{table}

\vspace{+1mm}
\noindent\textbf{Tool and Distortion Sensitivity.}
Table~\ref{tab:pair-sensitivity} presents a replacement study that supplies the ACC-trained, tool-free Qwen3-VL-8B-FT baseline (Table~\ref{tab:tool_usage}) with Pair-IQA's acquired evidence on the same tool-selected pairs, yielding Qwen3-Re. Across all $1{,}650$ tool-selected pairs, Pair-IQA achieves $62.24\%$ accuracy, exceeding Qwen3-FT and Qwen3-Re by $5.86$ and $3.89$ percentage points, respectively. Specifically, relative to Qwen3-FT, Qwen3-Re gains $3.32$ points on Zoom but loses $0.22$ points on Tone, whereas Pair-IQA improves over Qwen3-Re by $2.88$ and $5.52$ points, respectively. Pair-IQA improves on both subsets, supporting joint optimization of comparison and evidence use. It also outperforms both baselines on tool-selected color saturation, motion blur, and color shift pairs, covering the FR-IQA ranking issues discussed above. On color saturation, Pair-IQA reaches $82.19\%$, yielding the largest gain over Qwen3-Re among the three distortions ($5.48$ points).

\begin{table}[t]
\centering
\small
\setlength{\tabcolsep}{3pt}
\caption{Sensitivity experiments on tools and distortion types.}
\vspace{-2mm}
\label{tab:pair-sensitivity}
\resizebox{\columnwidth}{!}{%
\begin{tabular}{lrrrrr}
\toprule
Subset
& $N$
& Qwen3-FT
& Qwen3-Re
& Pair-IQA
& $\Delta$ \\
\midrule
\multicolumn{6}{l}{\textit{Tool-selected subsets}} \\
All called
& 1650 & 56.38 & 58.35 & 62.24 & $+3.89$ \\
Zoom
& 1021 & 53.10 & 56.42 & 59.30 & $+2.88$ \\
Gamma
& 629 & 61.70 & 61.48 & 67.00 & $+5.52$ \\
\midrule
\multicolumn{6}{l}{\textit{Representative distortions}} \\
Color saturation (type 7)
& 73 & 58.90 & 76.71 & 82.19 & +5.48 \\
Motion blur
& 75 & 74.67 & 82.67 & 85.33 & +2.67 \\
Color shift
& 72 & 70.83 & 79.17 & 81.94 & +2.78 \\
\bottomrule
\end{tabular}%
}
\vspace{-3mm}
\end{table}

%% file: Sections/5_Conclusion.tex
\section{Conclusion}

Reference fidelity does not always reflect perceptual preference, and VLMs may overlook the subtle differences that determine human preference. Reliable comparison, therefore, requires learning how to weigh competing quality cues and acquiring targeted visual evidence when the initial observation is insufficient. We presented Pair-IQA, a VLM-based framework that reformulates reference-based quality assessment as preference prediction between two content-aligned candidate images without assigning either image a privileged role. Pair-IQA combines pairwise reasoning with question-guided visual inspection, using synchronized zoom and tone equalization to acquire targeted evidence before the final decision making. Outcome-level GRPO learns this inspect-and-decide policy without annotated tool-use trajectories. Pair-IQA achieves an average accuracy of $86.2$ on the standard IQA datasets and $83.6$ on DiffIQA, improving over A-FINE by $2.6$ and $3.7$ points, respectively. The tool-use analyses further show that training increases the advantage of the tool-enabled pipeline over direct-only inference from $1.2$ to $6.9$ points and concentrates inspection on perceptually close pairs.

\vspace{+1mm}
\noindent\textbf{{Limitations.}}
Current VLMs are not natively optimized for multi-image inputs in the IQA task, so the correspondence and additional tool views may become less reliable as the context grows. Reliable comparison across more candidates or longer multi-view inspection trajectories remains a challenging problem to be investigated.

%% file: appendix.tex
\setcounter{table}{0}
\setcounter{figure}{0}
\renewcommand{\thetable}{A.\arabic{table}}
\renewcommand{\thefigure}{A.\arabic{figure}}

\pdfbookmark[0]{Supplementary Material}{supplement}
\vspace{-20mm}
\section*{\centering \Large Pair-IQA: Reference-based Image Quality Assessment via Guided Inspection \\ \vspace{3mm}
-- Appendix --}

\vspace{+5mm}
In this appendix, we provide the following materials:

\medskip
\noindent
\begin{tabularx}{\linewidth}{@{}l@{\quad}>{\raggedright\arraybackslash}X@{}}
    \textbf{Appendix} \hyperref[sec:app_prompts]{\textbf{A}} &
    The prompts used in our main paper, supplementing the descriptions in Sec.~4.1 of the main paper. \\[1pt]

    \textbf{Appendix} \hyperref[sec:app_qualitative]{\textbf{B}} &
    Additional qualitative results for the tools, complementing  Fig.~3 and Tab.~4(c) of the main paper. \\[1pt]

    \textbf{Appendix} \hyperref[sec:app_activation]{\textbf{C}} &
    Representative cases showing tool activations, expanding Tab.~2 and Sec.~4.6 of the main paper. \\[1pt]

    \textbf{Appendix} \hyperref[sec:app_audit]{\textbf{D}} &
    The prompt used for Tool Question audit, expanding Tab.~4(c) and Sec.~4.5 of the main paper. \\[1pt]

    \textbf{Appendix} \hyperref[sec:app_fixed_views]{\textbf{E}} &
    Study on fixed and adaptive visual evidence, supporting the proposed methodological design.
\end{tabularx}

\vspace{+3mm}
\phantomsection
\label{sec:app_prompts}
\subsection*{A: Detailed Prompts}

The detailed prompts are presented below. Specifically, the \hyperref[prompt:direct_pairwise]{\textbf{Direct Pairwise Prompts}} are used for Qwen3-VL-8B-FT (the `+ Fine-tune' baseline in Table~1 of the main paper). The \hyperref[prompt:pair_iqa]{\textbf{Pair-IQA Prompts}} form a provisional assessment, generate a Tool Question, and select either the Zoom Viewer or Tone Equalizer. After the tool call, the \hyperref[prompt:pair_iqa_evidence]{\textbf{Pair-IQA Evidence Prompts}} guide the final comparison using the original pair and the acquired evidence.

\begin{tcolorbox}[
    promptbox,
    title={Direct Pairwise Prompt},
    phantomlabel={prompt:direct_pairwise}
]
\begin{lstlisting}[style=promptstyle]
System:
You are a careful image quality assessment assistant.

User:
Candidate A: <image>
Candidate B: <image>

Which image has better perceptual image quality?

Output Format:
<thinking>
Briefly compare Candidate A and Candidate B.
</thinking>
<answer>1 or 0</answer>

Meaning:
1 = Candidate A is better than Candidate B
0 = Candidate B is better than Candidate A

Rules:
- The <thinking> block is mandatory.
- The final decision must appear only inside <answer>.
- Do not output any score other than 1 or 0.
- Output nothing after </answer>.
\end{lstlisting}
\end{tcolorbox}

\begin{tcolorbox}[
    promptbox,
    title={Pair-IQA Prompt},
    phantomlabel={prompt:pair_iqa}
]
\begin{lstlisting}[style=promptstyle]
System:
You are a careful image quality assessment assistant.

User:
Candidate A: <image>
Candidate B: <image>

Compare Candidate A and Candidate B for image quality.
Choose which candidate is less degraded overall.

Use brief rubric notes in <thinking>.
Dimensions: Details, Artifacts, Tone/Contrast, Color Fidelity.
First form a provisional leaning from the rubric notes.
Before finalizing, ask one evidence-check question.
If any dimension is close, contested, subtle, or medium-confidence, call the one matching tool.
Do not reserve tools only for reversals; use them to confirm or correct a plausible leaning.
Answer directly only when the original images already give a clear, high-confidence winner.

You have 2 optional visual evidence tool(s). Use at most one.

# Tone Equalizer
{
  "name": "pairwise_gamma_align_tool",
  "description": "Create one A/B panel with original images and tone-normalized low-chroma versions. Use it to answer a concrete tone/color question that may affect the final A/B choice: after brightness or saturation dominance is reduced, which candidate still looks more degraded?",
  "parameters": {
    "type": "object",
    "properties": {
      "note": {
        "type": "string",
        "description": "The tone/color question you want the tool evidence to answer."
      }
    }
  }
}

# Zoom Viewer
{
  "name": "pairwise_zoom_in_tool",
  "description": "Create one A/B panel with the same selected local crop from both candidates. Use it to answer a concrete local-detail question that may affect the final A/B choice: in this region, which candidate has more blur, texture loss, edge damage, or local detail loss?",
  "parameters": {
    "type": "object",
    "properties": {
      "bbox_xyxy": {
        "type": "string",
        "description": "Crop box as X1,Y1,X2,Y2 in normalized image coordinates."
      },
      "note": {
        "type": "string",
        "description": "The local-detail question you want the tool evidence to answer."
      }
    },
    "required": ["bbox_xyxy"]
  }
}

# Example calls
<tool_call>
{"name": "pairwise_gamma_align_tool", "arguments": {"note": "Question: after reducing tone/color dominance, which candidate has more tone or color degradation?"}}
</tool_call>

<tool_call>
{"name": "pairwise_zoom_in_tool", "arguments": {"bbox_xyxy": "X1,Y1,X2,Y2", "note": "Question: in this region, which candidate has more local detail loss or artifacts?"}}
</tool_call>

A) Direct Decision:
<thinking>
Details: ...
Artifacts: ...
Tone/Contrast: ...
Color Fidelity: ...
Provisional leaning: ...
Conclusion: ...
</thinking>
<answer>1 or 0</answer>

B) Tool call:
<thinking>
Rubric notes: ...
Provisional leaning: ...
Tool question: ...
</thinking>
<tool_call>...</tool_call>

Meaning:
1 = Candidate A is better than Candidate B
0 = Candidate B is better than Candidate A
\end{lstlisting}
\end{tcolorbox}

\begin{tcolorbox}[
    promptbox,
    title={Pair-IQA Evidence Prompt},
    phantomlabel={prompt:pair_iqa_evidence}
]
\begin{lstlisting}[style=promptstyle]
Here is the result from the tool.

<<TOOL_RESULT>>

Use the tool evidence images only as additional visual evidence for the original A/B comparison.
The evidence is presented as separate A evidence and B evidence images.
Answer the visual question you asked.
Then state whether the tool evidence strengthens, weakens, reverses, or does not affect your provisional leaning.
Give a brief final decision now.

Output:
<thinking>
Tool question: ...
Tool evidence: ...
Effect on provisional leaning: strengthens / weakens / reverses / no change
Conclusion: ...
</thinking>
<answer>1 or 0</answer>
\end{lstlisting}
\end{tcolorbox}

\phantomsection
\label{sec:app_qualitative}
\subsection*{B: Additional Qualitative Results}

\begin{figure*}[!t]
    \centering
    \includegraphics[height=1.0\textheight]{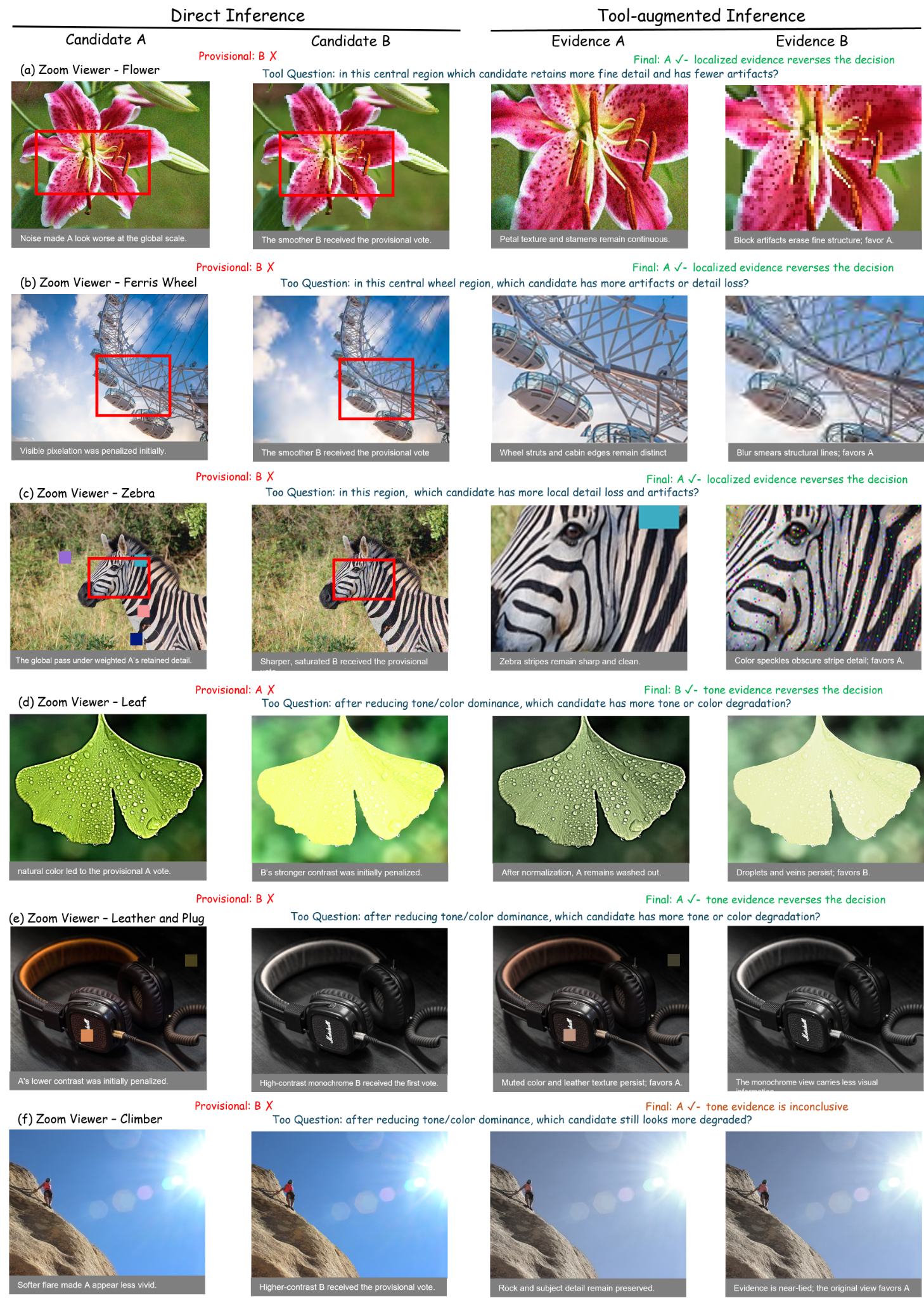}
    \caption{Additional qualitative trajectories for Pair-IQA. Rows (a)--(c) use the Zoom Viewer and rows (d)--(f) use the Tone Equalizer. The  left two columns show the original candidates, and the right two columns show the acquired evidence. Red boxes mark the corresponding Zoom regions. Each row includes its Tool Question, provisional preference, final preference, and concise evidence-based reasoning.}
    \label{fig:qualitative_appendix}
\end{figure*}

Fig.~\ref{fig:qualitative_appendix} presents six KADID-10K trajectories with Tool Questions and acquired evidence. Rows (a)--(c) use the Zoom Viewer to inspect local regions, while rows (d)--(f) use the Tone Equalizer to compare the candidates under aligned tone and reduced chroma. These examples show how targeted inspection can improve and confirm provisional preference.

\phantomsection
\label{sec:app_activation}
\subsection*{C: Representative Tool Activation Cases}

Table~\ref{tab:activation_cases} relates tool activation to visual cues in each pair. The Zoom Viewer is activated for localized differences in image detail, sharpness, and artifacts, whereas the Tone Equalizer is activated when color, contrast, saturation, or flare dominates the initial comparison. The cases also complement the score-gap analysis: pairs with similar $\Delta_{\mathrm{MOS}}$ can activate different tools because their uncertainties arise from different visual attributes.
These cases follow the complementary route observed in Table~4(a) of the main paper. The Zoom Viewer focuses on corresponding structures when global appearance provides limited evidence, while the Tone Equalizer reveals whether quality differences persist after photometric alignment. For the Tone Equalizer, Rows C and D remain similar after alignment, so the final comparison is determined from the original pair.

\begin{table*}[!b]
    \centering
    \scriptsize
    \caption{Representative activation cases from Fig.~\ref{fig:qualitative_appendix} in this appendix. Rows list the cases for each tool. $\Delta_{\mathrm{MOS}}$ is the absolute difference between the two official KADID-10K scores.}
    \label{tab:activation_cases}
    \setlength{\tabcolsep}{3.0pt}
    \renewcommand{\arraystretch}{1.08}
    \begin{tabular*}{\textwidth}{@{\extracolsep{\fill}}lcp{0.25\textwidth}ccp{0.31\textwidth}@{}}
        \toprule
        \textbf{Tool} & \textbf{Row} & \textbf{Visible trigger} & \textbf{$\Delta_{\mathrm{MOS}}$} & \textbf{Change} & \textbf{Acquired evidence} \\
        \midrule
        \multirow{3}{*}{\textit{Zoom Viewer}} & A & Noise versus fine floral detail & 0.94 & $B\!\rightarrow\!A$ & Petal and stamen continuity versus block artifacts \\
        & B & Smoothness versus structural sharpness & 1.54 & $B\!\rightarrow\!A$ & Wheel struts and cabin edges versus smeared lines \\
        & C & Defects versus artifacts & 0.17 & $B\!\rightarrow\!A$ & Blocked distortions versus artifacts \\
        \midrule
        \multirow{3}{*}{\textit{Tone Equalizer}} & D & Strong luminance/color contrast & 2.10 & $A\!\rightarrow\!B$ & Persistent leaf veins and droplets after normalization \\
        & E & Color information versus monochrome contrast & 0.10 & $B\!\rightarrow\!A$ & Preserved muted color and leather texture \\
        & F & Saturation-driven landscape preference & 0.37 & $B\!\rightarrow\!A$ & Both candidates remain similar after equalization \\
        \bottomrule
    \end{tabular*}
\end{table*}

\phantomsection
\label{sec:app_audit}
\subsection*{D: Independent Tool Question Audit}

We sample 150 Zoom Viewer trajectories and 150 Tone Equalizer trajectories. For each trajectory, GPT-5.6-SOL receives the original pair, the acquired evidence, the Tool Question, and the tool arguments. It independently evaluates question alignment, call appropriateness, evidence usefulness, and the overall question--tool--evidence chain. The \hyperref[prompt:audit_judge]{\textbf{Judge Prompt}}, \hyperref[block:audit_input]{\textbf{Input Format}}, and \hyperref[block:audit_output]{\textbf{Structured Output}} are provided below. The most frequent failure modes are region mismatch (37), invalid or misaligned evidence (29), suppression of a valid tone cue (25), overly generic questions (24), inconclusive evidence (21), and unnecessary tool use (15). Overall, failures occur more frequently during tool execution than Tool Question formulation.

\begin{tcolorbox}[
    promptbox,
    title={Independent Multimodal Judge Prompt},
    phantomlabel={prompt:audit_judge}
]
\begin{lstlisting}[style=promptstyle]
You are an independent auditor of tool use in pairwise image quality assessment. You will receive four ordered images: the original Candidate A and B, followed by tool-produced Evidence A and B. You will also receive the selected tool, its arguments, and the model's Tool Question.
Audit the question and tool call; do NOT choose the higher-quality candidate. Do not assume a hidden reference image, ground truth, prediction, or final answer.
Tool purposes:
1. Zoom Viewer: apply the same localized region to both candidates so local blur, texture/detail loss, edge integrity, noise, or artifacts can be compared at a useful scale.
2. Tone Equalizer: reduce global brightness, contrast, or color dominance in a paired, symmetric viewing condition so persistent clipping, color degradation, or hidden structure can be compared. Its output is counterfactual evidence and must not erase a valid tone difference without care.

Use these independent verdicts:
- question_verdict: Does the Tool Question express a concrete, visually answerable comparison aligned with the selected tool's target and purpose?
- call_verdict: Given only the original pair, is invoking this tool and using these arguments a reasonable response to the visible ambiguity?
- evidence_verdict: Are Evidence A/B aligned with the call, comparable, and useful for answering the Tool Question?
- overall_verdict: Holistic assessment of the question-call-evidence chain.

Each verdict must be exactly supported, uncertain, or unsupported. Use uncertain whenever the supplied images do not permit a reliable judgment. Give integer scores from 1 (poor) to 5 (excellent), a confidence from 0 to 100, zero or more failure modes, and concise diagnostic feedback. Keep feedback under 70 words.
\end{lstlisting}
\end{tcolorbox}

\begin{tcolorbox}[
    promptbox,
    title={Per-Sample Multimodal Input Template},
    phantomlabel={block:audit_input}
]
\begin{lstlisting}[style=promptstyle]
Sample ID: <sample_id>
Selected tool: <Tone Equalizer or Zoom Viewer>
Tool Question: <question>
Tool arguments (the note repeats the Tool Question):
<arguments_json>
The four images follow in fixed order. Judge the question-call-evidence chain using only these images and metadata.
Image 1 - Original Candidate A: <image>
Image 2 - Original Candidate B: <image>
Image 3 - Tool Evidence A: <image>
Image 4 - Tool Evidence B: <image>
\end{lstlisting}
\end{tcolorbox}

\begin{tcolorbox}[
    promptbox,
    title={Strict Structured-Output Schema},
    phantomlabel={block:audit_output}
]
\begin{lstlisting}[style=promptstyle]
{
  "type": "object",
  "properties": {
    "question_verdict": {"type": "string", "enum": ["supported", "uncertain", "unsupported"]},
    "call_verdict": {"type": "string", "enum": ["supported", "uncertain", "unsupported"]},
    "evidence_verdict": {"type": "string", "enum": ["supported", "uncertain", "unsupported"]},
    "overall_verdict": {"type": "string", "enum": ["supported", "uncertain", "unsupported"]},
    "question_alignment_score": {"type": "integer", "minimum": 1, "maximum": 5},
    "call_appropriateness_score": {"type": "integer", "minimum": 1, "maximum": 5},
    "evidence_usefulness_score": {"type": "integer", "minimum": 1, "maximum": 5},
    "overall_score": {"type": "integer", "minimum": 1, "maximum": 5},
    "confidence": {"type": "integer", "minimum": 0, "maximum": 100},
    "uncertainty_reason": {"type": "string"},
    "failure_modes": {
      "type": "array",
      "items": {
        "type": "string",
        "enum": ["none", "wrong_tool", "question_too_generic", "question_not_visually_grounded", "region_mismatch", "evidence_inconclusive", "tool_unnecessary", "tool_suppresses_valid_cue", "invalid_or_misaligned_output", "other"]
      }
    },
    "feedback": {"type": "string"}
  },
  "required": ["question_verdict", "call_verdict", "evidence_verdict", "overall_verdict", "question_alignment_score", "call_appropriateness_score", "evidence_usefulness_score", "overall_score", "confidence", "uncertainty_reason", "failure_modes", "feedback"],
  "additionalProperties": false
}
\end{lstlisting}
\end{tcolorbox}

\begin{table}[!h]
\centering
\small
\setlength{\tabcolsep}{2pt}
\renewcommand{\arraystretch}{1.08}
\caption{Fixed and adaptive visual evidence on KADID-10K. $p_A$ is the fraction of pairs for which the model selects A.}
\label{tab:pair-fixed-views}
\begin{tabular*}{\linewidth}{@{\extracolsep{\fill}}lrrrrrr@{}}
\toprule
Policy & ACC (\%)$\uparrow$ & $p_A$ (\%) & Input tok. & Output tok. & Pairs/s$\uparrow$ & GPU h$\downarrow$ \\
\midrule
Direct & 84.7 & 49.8 & 496.0 & 159.9 & 8.33 & 1.85 \\
\midrule
Forced: Equalizer & 87.4 & 57.1 & 933.2 & 141.6 & 6.29 & 2.45 \\
\midrule
Forced: 3 crops & 90.2 & 52.7 & 2397.6 & 140.3 & 2.66 & 5.77 \\
Forced: 3 crops + Equalizer & 90.6 & 51.6 & 2815.8 & 139.9 & 2.28 & 6.74 \\
\midrule
Forced: 5 crops & 90.1 & 53.1 & 3653.4 & 139.2 & 1.78 & 8.65 \\
Forced: 5 crops + Equalizer & 90.3 & 52.8 & 4071.1 & 138.8 & 1.60 & 9.61 \\
\midrule
Adaptive: Pair-IQA & 91.6 & 49.9 & 1251.3 & 201.8 & 4.87 & 3.16 \\
\bottomrule
\end{tabular*}
\par\smallskip
{\footnotesize\raggedright
$^{\dagger}$~Forced policies supply all prescribed views in a single request using a short comparison prompt. \textbf{\textit{They omit tool selection and the follow-up question.}} Adaptive inference includes tool instructions and, when a tool is called, resubmits the conversation with the returned views.\par}
\end{table}

\phantomsection
\label{sec:app_fixed_views}
\subsection*{E: Fixed and Adaptive Visual Evidence}

\noindent To further investigate whether a second look can improve quality judgment, we compare seven policies on the same KADID-10K image pairs in Table~\ref{tab:pair-fixed-views}. Direct sees only the originals; the five forced policies further receive matched crops and the Zoom Viewer receives tone-aligned views; for Tone Equalizer, it further receives both. Zooming helps to attend corresponding regions in A and B. The equalizer reduces differences in brightness and suppresses color, which may help to reveal texture loss but can obscure an exposure defect. Pair-IQA can judge the originals immediately or request one additional comparison. Since the prompts and number of turns also vary, the table compares complete inference policies.

\begin{itemize}
    \setlength{\itemsep}{0.45\baselineskip}
    \setlength{\parsep}{0pt}

    \item[\ding{172}] \textbf{Does more visual evidence always help?}
    Increasing the number of crops from three to five for zooming expands spatial coverage and introduces approximately 1,256 additional input tokens per pair. However, accuracy slightly decreases under both settings (with and without Equalizer). Additional regions may contain redundant or irrelevant information that competes with informative visual cues for attention. This issue may be particularly pronounced for smaller dense VLMs, whose capacity to effectively integrate increasingly long visual contexts can be limited. The utility of additional views therefore depends on their relevance to the underlying distortion.

    \item[\ding{173}] \textbf{How do different visual policies interact?}
    Combining Equalizer with three or five crops improves accuracy by 0.4 and 0.2 percentage points, respectively, suggesting that tone-aligned views provide complementary information for quality assessment. However, the equalizer alone increases $p_A$ from 49.8\% to 57.1\%, despite the nearly balanced ground-truth preferences. This shift suggests that introducing transformed views can also influence the model's decision preference. The interaction between visual representations and model attention remains complex, making it difficult to determine a universally effective combination of views in advance.

    \item[\ding{174}] \textbf{Learning when and where to look again.}
    Pair-IQA combines explicit tool instructions with a selection policy learned through GRPO. Conditioned on the original image pair, the model learns whether further inspection is necessary and which visual evidence to acquire. This adaptive strategy achieves the highest accuracy of 91.6\%, outperforming the strongest fixed policy by 1.0 percentage while maintaining a balanced selection preference ($p_A=49.9\%$). The benefits also extend to computational efficiency. By selectively acquiring additional evidence, Pair-IQA reduces GPU hours by 45.2\% compared with the forced three-crop policy and by 53.1\% compared with the strongest fixed policy.

\end{itemize}

\vspace{+1mm}
\noindent\textit{Profiling protocol.} We measure throughput with 48 concurrent requests on four GPUs (PPU 1.0). We compute GPU hours by multiplying the elapsed time in hours by four, excluding model initialization and warmup.

\clearpage
\thispagestyle{empty}

